\documentclass[pdflatex,referee,sn-vancouver-num]{sn-jnl}
\usepackage[T1]{fontenc}
\usepackage{lmodern}
\usepackage{graphicx,amsmath,amssymb,booktabs,array,textcomp,xcolor}
\usepackage{microtype}
\usepackage{placeins}
\hypersetup{hidelinks,
  pdftitle={Data-Efficient Sim-to-Real Transfer for Multi-Agent Trajectory Generation in Professional Soccer},
  pdfauthor={Takayuki Mizuno, Shouji Fujimoto, Atushi Ishikawa, Takuma Narizuka, Hiroshi Iyetomi},
  pdfsubject={Journal of Big Data, Research}}
\newcommand{\tok}[1]{\texttt{[#1]}}
\newcommand{\eop}{\tok{EOP}}
\newcommand{\eof}{\tok{EOF}}
\newcommand{\eFootball}{eFootball\texttrademark}
\newcolumntype{L}[1]{>{\raggedright\arraybackslash}p{#1}}
\newcolumntype{C}[1]{>{\centering\arraybackslash}p{#1}}
\newcommand{\tabnote}[1]{\par\smallskip\noindent
  \parbox{\linewidth}{\raggedright\fontsize{8.5}{10.5}\selectfont #1\par}\par}

\begin{document}
\articletype{RESEARCH}
\title[Sim-to-real transfer for soccer trajectory generation]{Data-Efficient Sim-to-Real Transfer for Multi-Agent Trajectory Generation in Professional Soccer}

\author*[1]{\fnm{Takayuki} \sur{Mizuno}}\email{mizuno@nii.ac.jp}
\author[2]{\fnm{Shouji} \sur{Fujimoto}}
\author[2]{\fnm{Atushi} \sur{Ishikawa}}
\author[3]{\fnm{Takuma} \sur{Narizuka}}
\author[3]{\fnm{Hiroshi} \sur{Iyetomi}}

\affil*[1]{\orgname{National Institute of Informatics},
  \orgaddress{\street{2-1-2 Hitotsubashi, Chiyoda-ku}, \city{Tokyo} \postcode{101-8430}, \country{Japan}}}
\affil[2]{\orgdiv{Department of Information Engineering}, \orgname{Kanazawa Gakuin University},
  \orgaddress{\street{10 Sue-machi}, \city{Kanazawa}, \state{Ishikawa} \postcode{920-1392}, \country{Japan}}}
\affil[3]{\orgdiv{Department of Data Science}, \orgname{Rissho University},
  \orgaddress{\street{1700 Magechi}, \city{Kumagaya}, \state{Saitama} \postcode{360-0194},~\country{Japan}}}

\abstract{\doublespacing Multi-agent trajectory generation in professional soccer is constrained by the cost and scarcity of tracking data. We propose a data-efficient sim-to-real framework: an autoregressive Transformer is pretrained on 4250 of the 5000 eSoccer matches---soccer video-game matches played automatically with \eFootball{}---with the 22 players and the ball represented as discrete position tokens, and adapted to Japan's 2023 J1 League tracking data by low-rank adaptation (LoRA). The target is a whole half rather than a short local play: because play boundaries are tokens, the model starts from three frames and, with no further real input, generates all players and the ball to the end of the half, across dead balls and restarts, without restart-type labels. Pretraining greatly reduces the real data required: LoRA with 50 matches reaches the test loss of scratch training with all 245 (0.6697 versus 0.6695; roughly fivefold), LoRA with 10 matches that of about 130 scratch matches, and full fine-tuning performs similarly. None of the generated first halves (500 eSoccer, 306 J1) meets our predefined severe-breakdown criteria, restart-position consistency is comparable to real data (J1: 97.9\% versus 96.8\%), and the distributions of goals per half, play duration, ball-to-nearest-player distance, and speed largely follow those of real matches in both domains. An open-data experiment with FootySim and SkillCorner reproduces the transfer benefit (cross-entropy 0.773 to 0.650). Simulated soccer, despite its domain gap, supplies transferable spatiotemporal structure for whole-half generation of professional soccer from scarce real data.}

\keywords{eSoccer, low-rank adaptation, multi-agent trajectory generation, parameter-efficient fine-tuning, sim-to-real transfer, soccer tracking data, synthetic data pretraining}

\maketitle

\section{Introduction}\label{sec:intro}

Soccer is a rare example of a fully observed human many-body system: the positions of 22 players and the ball are recorded at every instant \cite{b1}, and individual decisions accumulate into collective patterns such as formations, pressing, and the switching between attack and defense \cite{b2}; the game is thus a representative instance of multi-agent trajectory generation \cite{b3,b4}. Our target is not the forecasting or imputation of a local play but the long-horizon generation of the in-play trajectories of all 23 entities over a whole half, across play boundaries: the end of a play and the restart configuration after the dead ball are handled by the same sequence model, which must therefore acquire the ``grammar'' of the game, in which a ball leaving the field is followed by a restart from a rule-determined position (throw-in, corner kick, goal kick, or kick-off), without being given the restart type. Existing sports trajectory models \cite{b5,b6,b7,b8,b27,b28,b29} forecast, impute, or generate scenes of seconds to tens of seconds within a play, and reinforcement-learning (RL) systems built on football simulators \cite{b9,b10,b11,b12} learn winning policies, mostly in simplified small-sided scenarios; statistically reproducing the collective motion of real matches is outside their scope (Section~\ref{sec:related}). Such generation supplies synthetic tracking data, tactical what-if simulation, and a testbed for collective-motion science \cite{b1}.

The obstacle is data. Professional optical tracking data are commercial products with substantial cost, licensing, and redistribution restrictions \cite{b1}, a league season yields at most 300--380 matches (here, all 306 matches of the 2023 season of Japan's first division, the J1 League, from DataStadium \cite{b18}), and open data are far smaller (20 A-League matches from SkillCorner \cite{b13}). A whole season is only about $1.6\times10^{8}$ tokens in our representation ($\approx5\times10^{5}$ per match), orders of magnitude below the corpora used to pretrain large language models, and our scratch-training curve (Section~\ref{sec:res-eff}) confirms the data-limited regime: from scratch, 245 real matches reach a test loss (0.6695) no better than 50 matches with a pretrained model with low-rank adaptation (LoRA) (0.6697), and 10 matches give 0.883 against 0.699 with LoRA. For the model size, training setup, and data used here, real tracking data alone are therefore insufficient; the question is how such a model can be established when real data are this scarce.

Our answer is to treat game simulation as a large-scale synthetic data source. Throughout this paper, eSoccer denotes soccer video games in general; such a game embeds the rules, the pitch geometry, and the roles and interactions of eleven players per team, and generates matches cheaply in bulk \cite{b14,b15}. As the eSoccer platform we adopt \eFootball{} (Konami Digital Entertainment) \cite{b24} and use 5000 matches played automatically between its built-in artificial intelligence (AI) teams, 16 times the number of J1 matches: each 30-minute match is about $1.6\times10^{5}$ tokens of in-play frames in our representation, and the corpus about $8\times10^{8}$ tokens. eSoccer is, however, not real soccer: there is a reality gap \cite{b15} in speeds, play duration (per-match mean 113 s versus 33 s in J1), ball control (the ball is within 0.5 m of a player 16\% versus 48\% of the time), and event frequencies, and the pretrained model applied to J1 without adaptation attains a test loss of 1.196 versus 0.646 after adaptation. Our hypothesis is that eSoccer supplies, in abundance, the spatiotemporal structure common to all soccer (positioning, interaction, formations, the connection between consecutive plays), so that a small amount of real data suffices to correct what is specific to human professional matches (speed, event frequency, inter-team distance); hence large-scale synthetic pretraining followed by parameter-efficient adaptation with LoRA \cite{b16}. For machine learning on big data, the same recipe (volume from about $8\times10^{8}$ synthetic tokens, value from a real sample five times smaller, veracity from statistical verification) applies to any data-scarce multi-agent spatiotemporal domain, such as traffic, crowds, or in-store customer flows.

We model soccer as a language: trajectories are verbalized as sequences of discrete position and entity tokens with end-of-frame (\eof) and end-of-play (\eop) delimiters, and a decoder-only Transformer based on the Large Language Model Meta AI (LLaMA) architecture \cite{b17} (125.9 million parameters) is trained by next-token prediction, given only the word order and no interaction rule. This continues our group's language-model approach to human mobility \cite{b19,b20,b21,b22} and extends it from a single agent within one data source to a coupled system of 23 interacting entities transferred from a synthetic game engine to human professional matches, validated by rule consistency and collective statistics rather than position-prediction accuracy (Section~\ref{sec:related}). Three adaptation strategies, training from scratch on J1 data only, full fine-tuning, and LoRA \cite{b16}, are compared with 10 to 245 J1 training matches under the same architecture, batch size, optimization-step budget, and checkpoint-selection protocol, with method-specific learning rates.

We ask three research questions (RQs). \emph{RQ1 (data efficiency):} by how much does eSoccer pretraining reduce the real data needed for J1 generation, and does the choice between full fine-tuning and LoRA matter? \emph{RQ2 (soccer plausibility):} to what extent do generated matches agree with, and where do they depart from, real matches in physical plausibility, consistency with the laws of the game, and the distributions of soccer statistics, assessed in eSoccer and J1 with 95\% confidence intervals (CIs) from match-level $t$-tests, the size of a difference being judged against the between-match standard deviation (SD) of real matches? \emph{RQ3 (reproducibility):} can the pipeline be reproduced from public resources (FootySim \cite{b23}, SkillCorner \cite{b13}) without the commercial data?

Our contributions are threefold. (1) \emph{A data-efficient sim-to-real pipeline:} eSoccer pretraining followed by parameter-efficient adaptation, in which pretraining is what matters, most at the 10--25-match scale of open datasets, where LoRA is worth 7--13 times as many scratch matches (LoRA with 10 matches equals scratch training with about 130), while LoRA with 50 matches matches scratch training with all 245 (fivefold); LoRA and full fine-tuning reach similar best losses, LoRA being the more robust and cheaper option. (2) \emph{Long-horizon generation of in-play trajectories over a whole half across play boundaries, with multi-level plausibility validation:} 22 players and the ball are generated over the in-play frames of a whole half from a three-frame prompt, with no further real input, including \eop\ and the restart configurations, and evaluated by (a) physical plausibility (no severe breakdown), (b) rule consistency (restart-position consistency after line exits comparable to real data in both domains), and (c) the distributions of goals, play duration, speeds, and ball-to-nearest-player distance \cite{b1,b2}, which follow those of real matches in both domains, the remaining differences (a shift toward lower speeds in J1 and fewer goals) being quantified by match-level $t$-tests; the protocol tests whether position-consistent restarts emerge from coordinates without explicit restart-type labels. (3) \emph{Open-data confirmation} of the transfer benefit with FootySim \cite{b23} and SkillCorner \cite{b13}.

\section{Related work}\label{sec:related}

\subsection{Multi-agent trajectory modeling in sports and its evaluation}
Multi-agent trajectory modeling grew out of pedestrian trajectory prediction \cite{b3,b4}. In sports, baller2vec applied a multi-entity Transformer to National Basketball Association (NBA) tracking data \cite{b5}, TranSPORTmer unified forecasting, imputation, and game-state classification \cite{b6}, variational recurrent models generated diverse plays \cite{b7}, off-screen players were predicted in football \cite{b8}, and Sports-Traj unified prediction and imputation \cite{b29} (see \cite{b1} for a survey). Closer to our setting, JointDiff \cite{b27} generates multi-agent trajectories jointly with discrete possession events by diffusion, supports conditional generation, and argues, as we do, that individual-level average displacement error (ADE) and final displacement error (FDE) cannot capture scene-level coherence, replacing them with scene-level metrics; its soccer experiments, however, concern scenes of 6.4 s and exclude scenes containing out-of-play intervals. GenTac \cite{b28} generates long-horizon trajectories jointly with tactical events, and SportsNGEN \cite{b30} generates sustained tennis gameplay with a Transformer decoder validated against match statistics. Our setting differs in three respects: generation runs across play boundaries (dead ball and restart) over the in-play frames of a whole half, without explicit restart-type labels; the scarcity of real tracking data is treated as the central problem and addressed by sim-to-real pretraining; and validation asks whether the laws of the game (restart positions) and match-level statistics are reproduced, judged by match-level tests against the between-match variability of real matches. Because likelihood and sample quality do not coincide, such a distributional comparison is required in addition to cross-entropy; we repurpose the standard statistics of soccer analytics \cite{b1,b2} for it.

\subsection{Learning to play football in simulation}
RoboCup \cite{b9} and Google Research Football \cite{b10} are the standard testbeds; most studies control one or a few players in simplified scenarios \cite{b10,b12}, and TiKick \cite{b11} and TiZero \cite{b12} address the full 11-versus-11 game. We share the premise that a game engine produces unlimited matches cheaply, but use built-in-AI match logs \cite{b24} as a pretraining corpus instead of training agents.

\subsection{Trajectory generation as language modeling and sim-to-real transfer}
Discretizing positions into tokens and applying an autoregressive language model (here LLaMA \cite{b17}) has been developed in our group for individual daily trajectories \cite{b19}, in-store customer journeys \cite{b20,b21}, and the small-data adaptation of human mobility \cite{b22}. The present study differs in the three respects stated in Section~\ref{sec:intro} (23 coupled entities, synthetic-to-real transfer, and rule- and statistics-based validation). Sim-to-real transfer in robotics and RL \cite{b15} and training-data generation from game engines \cite{b14} share one lesson, that simulators are cheap and abundant but leave a reality gap; combining this with the pretrain-then-adapt paradigm \cite{b17} and parameter-efficient adaptation \cite{b16}, we place the object of sim-to-real transfer on the generative distribution of collective trajectories rather than on a control policy, quantify the gap (zero-shot versus adapted), and shrink it from a small amount of real data.

\section{Datasets}\label{sec:data}

Table~\ref{tab:datasets} summarizes the four datasets: two proprietary ones for the main experiment and two public ones for the reproducibility experiment (RQ3).

\begin{table}[htbp]
\caption{Datasets for pretraining, adaptation and evaluation}\label{tab:datasets}
\setlength{\tabcolsep}{3pt}
\renewcommand{\arraystretch}{1.18}
\begin{tabular*}{\textwidth}{@{\extracolsep{\fill}}L{32mm}L{34mm}C{30mm}C{19mm}L{39mm}@{}}
\toprule
Dataset & Source and role & Matches \newline (train / val. / test) & Frame rate \newline (fps) & Use in the study \\
\midrule
eSoccer \newline (generated with \eFootball{} \cite{b24}) & Konami Digital Entertainment Co., Ltd. \newline Pretraining & 5000 \newline (4250 / 500 / 250) & $10 \to 2$ & Built-in AI teams play two 15-min halves. Generation uses 500 validation first halves. \\
\midrule
J1 League \newline 2023 \cite{b18} & DataStadium Inc. \newline Optical tracking for adaptation & 306 \newline (245 / 31 / 30) & $25 \to 3.125$ & Adaptation uses 10, 25, 50, 100, 200 or 245 matches. Generation uses all 306 first halves. \\
\midrule
FootySim \cite{b23} & Public simulator \newline Pretraining for replication & 5000 \newline (4250 / 500 / 250) & $10 \to 2$ & Used to replicate the pipeline with public resources. \\
\midrule
Australian A-League 2024/25 \cite{b13} & SkillCorner Open Data \newline Adaptation for replication & 20 \newline (10 / --- / 10) & $10 \to 3.33$ & The first 10 matches are used for adaptation and the remaining 10 for evaluation. \\
\bottomrule
\end{tabular*}
\tabnote{All four datasets contain two-dimensional positions for 22 players and the ball. Frame rates are shown before and after subsampling in frames per second (fps). Val. denotes validation. A dash indicates that no separate validation set was used.}
\end{table}

\subsection{eSoccer dataset generated with \eFootball{} (Konami Digital Entertainment)}\label{sec:data-esoccer}
The pretraining corpus is an eSoccer dataset generated with the soccer video game \eFootball{}: 5000 matches played automatically between its built-in AI-controlled teams, provided by Konami Digital Entertainment Co., Ltd. \cite{b24}; each match lasts 30 minutes (two 15-minute halves). The original logs record the 23 entities representing the 22 players on the pitch and the ball at 10 frames per second (fps); the preprocessed trajectories are sampled at 2 fps, and plays are delimited by the in-play status recorded in the game log. The matches are split into 4250 training, 500 validation, and 250 test matches. In the token representation of Section~\ref{sec:method-token}, each 30-minute match at 2 fps amounts to about $1.6\times10^{5}$ tokens of in-play frames (about 93\% of the frames are in play) and the corpus to roughly $8\times10^{8}$ tokens, five times the $1.6\times10^{8}$ tokens of the J1 season.

\subsection{Professional soccer tracking data from the J1 League}\label{sec:data-j1}
The target domain is real professional soccer: all 306 matches of the 2023 J1 League season, constructed from the optical tracking data of DataStadium Inc.\ \cite{b18}. The original data are sampled at 25 fps and subsampled to 3.125 fps (every 8th frame; Section~\ref{sec:method-fps}). Plays are delimited by the official event records; short gaps inside a play are linearly interpolated, and plays shorter than 40 original frames are discarded (except the first play of each half). The matches are split into 245 training, 31 validation, and 30 test matches: the validation matches serve model selection and the frame-rate selection of Section~\ref{sec:method-fps}, the test matches, unseen during adaptation and selection, serve the reported losses (Section~\ref{sec:res-eff}), and the generation analysis of Sections~\ref{sec:res-plaus} and \ref{sec:res-stat} uses all 306 first halves (Section~\ref{sec:method-gen}).

\subsection{Simulated matches for replication with FootySim}\label{sec:data-footysim}
Because the \eFootball{} match logs cannot be redistributed, we replicate the pretraining stage with the publicly available simulator FootySim \cite{b23}, which records the positions of the 22 players and the ball, together with ball possession, every 100 ms (10 fps); we subsample the trajectories to 2 fps, the rate of the eSoccer data. Its simplified agent-based rules differ from real football in, e.g., assist frequency, passing volume, and running distance, so it is not a realistic surrogate but an open substitute for the proprietary pretraining data, used to test the reproducibility of the framework. We generate 5000 FootySim matches, split into 4250 training, 500 validation, and 250 test matches.

\subsection{Open SkillCorner tracking data from the Australian A-League}\label{sec:data-skillcorner}
As an open alternative to the J1 data, we use the freely available open tracking data of SkillCorner \cite{b13}: 20 matches of the 2024/25 Australian A-League with the trajectories of 22 players and the ball at 10 fps, subsampled to 3.33 fps (every third frame). The first 10 matches are used for adaptation and the remaining 10 for evaluation; because no separate validation matches are available, the checkpoint with the minimum loss on the 10 evaluation matches is selected, in the same way for scratch training and LoRA. With 20 matches against 306 in the main experiment, this dataset tests the reproducibility of the adaptation procedure, not the full-scale performance.

\section{Methods}\label{sec:method}

\subsection{Spatial tokenization and sequence construction}\label{sec:method-token}
We extend the position tokenization of \cite{b19,b20,b21,b22} to a multi-entity setting. A rectangular region of about $111.6\;\mathrm{m}\times72.3\;\mathrm{m}$ centered at the pitch center (the $105\;\mathrm{m}\times68\;\mathrm{m}$ pitch enlarged by 1/32 on each side so that positions outside the lines are representable) is divided into $128\times64=8192$ grid cells of $0.87\;\mathrm{m}\times1.13\;\mathrm{m}$, each represented by a unique \emph{position token}.

The ball and the players are identified by 23 \emph{entity tokens} (\tok{B}; \tok{H01}--\tok{H11} and \tok{A01}--\tok{A11} for the home and away teams), assigned at kick-off by position as goalkeeper (GK), defender (DF), midfielder (MF) or forward (FW) and, within a category, from right to left when facing the attacking direction; a substitute inherits the token of the player he replaces. Two special tokens delimit the sequence: \eof\ marks the end of a frame, and \eop\ replaces it after the last frame of a play; \eop\ is a separator inside the sequence, not a terminal symbol.

\begin{figure}[htbp]
\centering
\includegraphics[width=\linewidth]{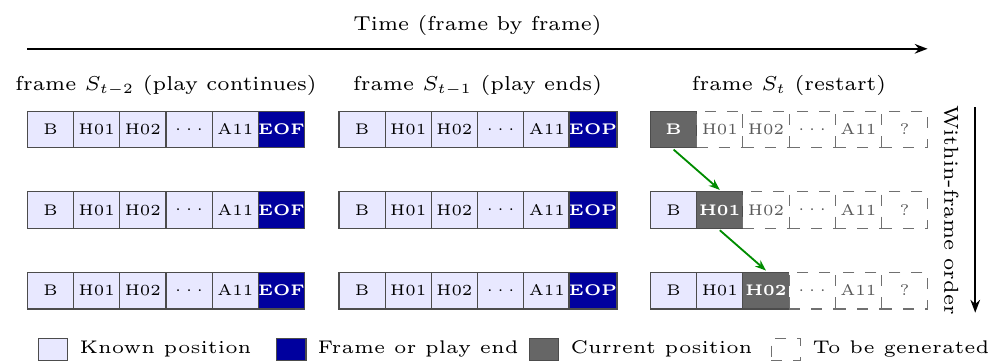}
\caption{\textbf{Sequence construction and autoregressive generation.} Each frame contains 23 position tokens for the ball and the 22 players in a fixed order. Entity tokens are omitted for clarity. The delimiter \eof\ marks the end of a frame within a play. At the end of a play, \eop\ replaces \eof\ and the next frame specifies the restart configuration. The rows show successive steps in the generation of that frame.}\label{fig:sequence}
\end{figure}

The state of all 23 entities at time $t$ is written as the 46-token block
\begin{align}
S_t={}&\tok{B}\,p_{B,t}\;\tok{H01}\,p_{H01,t}\cdots\tok{H11}\,p_{H11,t}\nonumber\\
&\tok{A01}\,p_{A01,t}\cdots\tok{A11}\,p_{A11,t},
\label{eq:state}
\end{align}
where $p_{i,t}$ is the position token of entity $i$ at time $t$. The in-play frames of a first half form a single token sequence obtained by concatenating the frame states in temporal order, each followed by one delimiter, \eof\ if the next frame continues the same play and \eop\ if the next frame is the first frame of a new play (a restart):
\begin{equation}
S_1\,\eof\;S_2\,\eof\;\cdots\;S_k\,\eop\;S_{k+1}\,\eof\;\cdots,
\label{eq:sequence}
\end{equation}
where $S_k$ is the last frame of a play and $S_{k+1}$ the restart configuration; one frame occupies 47 tokens. Since the first half is learned and generated as one sequence by next-token prediction, play endings and restart configurations are handled by the same model and in the same framework as the position tokens, with no restart-type label (Fig.~\ref{fig:sequence}).

\subsection{Model architecture and adaptation strategies}\label{sec:method-model}
\subsubsection{Model architecture}
The generator is a LLaMA-style decoder-only autoregressive Transformer \cite{b17} with 12 layers, hidden size 768, 12 attention heads, a feed-forward dimension of 3072, and rotary position embedding (RoPE) \cite{b25}, totaling 125.9 million parameters (Table~\ref{tab:hyper}). The training objective is next-token prediction with the cross-entropy $\mathcal{L}(\theta)=-\frac{1}{N}\sum_{j=1}^{N}\log p_{\theta}(x_j\mid x_{<j})$ averaged over all $N$ tokens of a sequence, including the entity tokens; all losses reported below are such per-token averages over the 47 tokens of a frame. Because the entity tokens are deterministic given the format, their loss is near zero for every model compared, so the reported losses in effect compare the prediction of positions and play boundaries. The model is pretrained on the eSoccer trajectories with a sequence length of 4089 tokens (87 frames, about 44 s at 2 fps), an effective batch size of 64, and a learning rate of $10^{-4}$ for 10 epochs; the final validation loss was 0.519, with no sign of overfitting.

\begin{table}[htbp]
\caption{Model architecture and hyperparameters for training and adaptation}\label{tab:hyper}
\renewcommand{\arraystretch}{1.12}
\begin{tabular*}{\textwidth}{@{\extracolsep{\fill}}L{23mm}L{51mm}L{82mm}@{}}
\toprule
Group & Item & Value \\
\midrule
Architecture & Model and positional encoding & LLaMA-style decoder-only Transformer \cite{b17} with RoPE~\cite{b25} \\
 & Layers / hidden size / attention heads & 12 / 768 / 12 \\
 & Feed-forward dimension & 3072 \\
\midrule
Training & Learning rate & $10^{-4}$ for pretraining, scratch training and full fine-tuning, $2\times10^{-4}$ for LoRA \\
 & Effective batch size & 64 \\
 & Training budget & 10 pretraining epochs, 28\,170 adaptation steps \\
 & Checkpoint selection for adaptation & Minimum validation loss \\
\midrule
LoRA & Rank $r$ / $\alpha$ / dropout & 64 / 128 / 0.05 \\
 & Target modules & Query, key, value, output, gate, up and down projections \\
 & Trainable parameters & Approximately 13.6 million (10.8\%) \\
\bottomrule
\end{tabular*}
\end{table}

\subsubsection{Adaptation to professional soccer}
We compare three strategies under the same architecture, batch size, optimization-step budget, and checkpoint-selection protocol, with method-specific learning rates: \emph{training from scratch} (all parameters, J1 data only, random initialization), \emph{full fine-tuning} (all parameters, initialized from the eSoccer-pretrained model), and \emph{LoRA fine-tuning} \cite{b16}, which initializes from the same pretrained model, freezes its weights $W$, and learns only a low-rank update $W'=W+(\alpha/r)BA$ with $B\in\mathbb{R}^{d\times r}$, $A\in\mathbb{R}^{r\times k}$, $r=64$, $\alpha=128$, and dropout 0.05 for each target linear layer (the query, key, value, and output projections of attention and the gate, up, and down projections of the feed-forward blocks in all 12 layers); the trainable parameters amount to 13.6 million, or 10.8\% of the model.
The adaptation protocol is common to the three strategies except for the learning rate, $10^{-4}$ for scratch training and full fine-tuning and $2\times10^{-4}$ for LoRA (the defaults of the respective recipes; no hyperparameter search was performed): effective batch size 64, training subsets of 10, 25, 50, 100, 200, and 245 matches (the full training split), a maximum of 28\,170 optimization steps without early stopping, and model selection by the checkpoint with the minimum loss on the 31 validation matches (one run per setting); the losses reported in Section~\ref{sec:res-eff} are those of the selected checkpoints on the 30 test matches (test loss).

\subsection{Symmetry-based data augmentation and side-swap correction}\label{sec:method-sym}
A soccer configuration does not depend on which end a team defends or on which team is called ``home.'' We therefore augment each training trajectory into eight symmetry-equivalent copies: four geometric transformations (identity, left--right reflection, front--back reflection, and 180$^\circ$ rotation), each with and without the home and away labels swapped; the copies are used only in training.

A single-axis reflection, however, reverses left and right relative to the attacking direction and would violate the right-to-left convention of Section~\ref{sec:method-token}. We therefore apply a \emph{side-swap correction}: in the four single-axis reflections, the entity tokens of laterally paired slots are exchanged by a mirror permutation, so that a token always denotes the same side relative to the attacking direction. The 180$^\circ$ rotation preserves handedness and requires no correction.

\subsection{Temporal alignment between eSoccer and professional soccer}\label{sec:method-fps}
\begin{figure}[htbp]
\centering
\includegraphics[width=85mm]{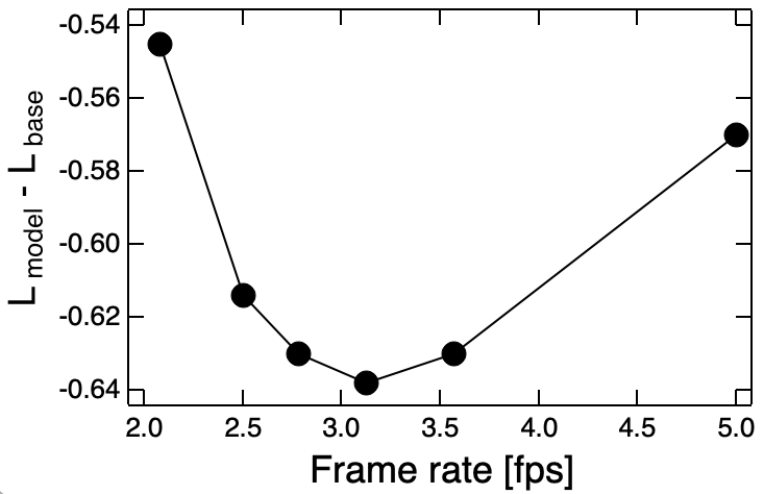}
\caption{\textbf{Selection of the J1 League frame interval.} The vertical axis shows the validation cross-entropy of the LoRA-adapted model minus that of a first-order Markov baseline. J1 trajectories recorded at 25 fps were subsampled by factors $k=5,7,8,9,10,12$. The minimum spans 2.78--3.57 fps. We selected 3.125 fps ($\Delta t=0.32$ s).}\label{fig:fps}
\end{figure}

The pretraining data are sampled at 2 fps, whereas the J1 tracking data are recorded at 25 fps, and the frame interval determines how the pretrained transition statistics transfer. We selected the J1 frame interval by subsampling the 25-fps trajectories by factors $k=5$ to 12 (5 to 2.08 fps), adapting the pretrained model with LoRA at each rate, and comparing the validation cross-entropy relative to a first-order Markov (bigram) baseline recomputed at the same rate, which removes the intrinsic decrease of entropy with coarser sampling (Fig.~\ref{fig:fps}). The minimum is broad (2.78--3.57 fps), and we adopt 3.125 fps ($\Delta t=0.32$ s, $k=8$), at which the per-frame displacement of players ($\approx$0.76 m) is close to that of the 2-fps eSoccer data ($\approx$0.63 m).

\subsection{Generation procedure}\label{sec:method-gen}
The prompt is the first three frames of a real match ($S_1$ to $S_3$, each followed by \eof; spanning 0.64 s in J1 and 1.0 s in eSoccer), in the coordinate frame and with the entity assignment of that match; no later real position or play boundary is supplied, so everything after the prompt is generated freely. Entity tokens are inserted deterministically, and only the 23 position tokens and the trailing delimiter (\eof\ or \eop) of each frame are sampled at temperature $T=1.0$ without top-$k$ truncation (grammar-constrained sampling); when \eop\ is sampled, generation simply continues, so the restart configuration is itself generated. Top-$p$ sampling with $p=0.95$ is applied to the position tokens and not to the delimiter. When the context exceeds 4089 tokens, the oldest frame is dropped (a sliding window). Generation stops at the number of in-play frames of the source first half, so that each real first half has exactly one generated counterpart of the same length (the second half is not generated). Position tokens are decoded to the centers of their cells, and the real data are quantized to the same grid before any comparison. eSoccer is generated with the pretrained model (validation loss 0.519) and J1 with LoRA-245 (test loss 0.646); one J1 first half takes about 17.5 minutes on one NVIDIA A100 graphics processing unit (GPU). 

\subsection{Use of AI tools}
The authors used Claude (Anthropic) for English language editing and manuscript formatting, as well as for refining the illustration in Fig. 1 originally designed by the authors. The research design, model development and training, data analysis, and preparation of the original manuscript prior to language editing were carried out by the authors themselves. The authors have reviewed all text and numerical values generated by the AI tool and take full responsibility for the content of this article.

\section{Results}\label{sec:results}
Two experiments with different objects follow. The first (Section~\ref{sec:res-eff}) measures data efficiency by the next-token cross-entropy of the adapted models on held-out test matches. The second (Sections~\ref{sec:res-plaus} and \ref{sec:res-stat}) assesses the validity of free generation: given only the first three frames of a real first half (spanning 0.64 s in J1 and 1.0 s in eSoccer) as the initial condition, the model generates the in-play trajectories of the whole first half without being fed any subsequent real position or play boundary, and what is evaluated is the agreement between the distributions of match statistics of these free generations and of the real matches of the same season, not the prediction of each match's continuation.

\subsection{Data efficiency in professional soccer adaptation}\label{sec:res-eff}
\begin{figure}[htbp]
\centering
\includegraphics[width=105mm]{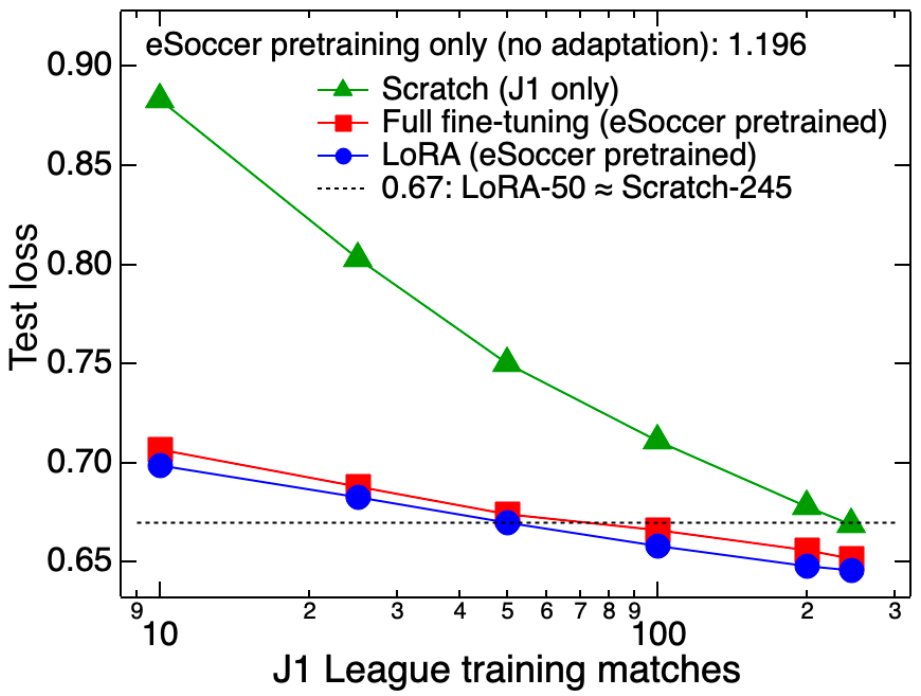}
\caption{\textbf{Data efficiency of adaptation to professional soccer.} Test cross-entropy on 30 held-out J1 matches is plotted against the number of training matches on a logarithmic scale. For each method, the selected checkpoint minimizes validation loss. Without adaptation, the pretrained model has a loss of 1.196. The dotted line at 0.67 marks the level reached by LoRA with 50 matches and by training from scratch with 245 matches. LoRA and full fine-tuning attain similar best losses.}\label{fig:eff}
\end{figure}

We first address RQ1. Fig.~\ref{fig:eff} shows the test loss, i.e., the cross-entropy on the 30 held-out J1 test matches at the checkpoint selected on the validation matches, as a function of the number of J1 training matches for the three strategies. The pretrained model applied to J1 without any adaptation gives 1.196, whereas after adaptation the loss falls to 0.646 (LoRA-245): the domain gap between eSoccer and professional soccer is real and large, and a small amount of real data removes most of it.

The decisive comparison is pretrained versus scratch: both pretrained strategies dominate scratch training at every data size, and the gap widens as the data shrink. With 10 matches, scratch training reaches only 0.883, whereas full fine-tuning and LoRA reach 0.707 and 0.699, values that scratch training attains only beyond 100 matches (0.711 at 100, 0.678 at 200); interpolating the scratch curve, LoRA-10 is worth about 127 scratch matches, a factor of 12.7 (7.3 at 25 matches, 4.9 at 50). With 50 matches, LoRA (0.6697) equals scratch training with all 245 matches (0.6695), the dotted line in Fig.~\ref{fig:eff} and the fivefold data efficiency stated in the abstract.

The choice between the two pretrained strategies matters much less. LoRA attains a lower best loss than full fine-tuning at all six data sizes, but only by 0.006--0.008 (0.646 versus 0.653 at 245 matches), a margin too small to support a claim of superiority; we therefore regard the two as reaching similar best losses and as differing mainly in their training dynamics. Beyond the best checkpoint, we also observed the post-optimum degradation: with 10 training matches, the final-to-best loss ratio was 4.8 for full fine-tuning, 3.6 for scratch training, and 2.9 for LoRA, and the ratio for LoRA with 245 matches was 1.02. Thus, in the evaluated settings, LoRA degraded less after the optimum than full fine-tuning did. In both strategies the largest weight changes were concentrated in layers 3--6 (query/key and feed-forward gate/up projections); in full fine-tuning the token embeddings and the output layer changed least.

\emph{Open-data reproducibility experiment.} To answer RQ3, we repeated the pipeline with public data only: pretraining on 5000 FootySim matches and adaptation to the 10 SkillCorner A-League matches released first, evaluating the loss on the 10 matches added later. The FootySim-pretrained model without adaptation gives 3.138; scratch training on the 10 matches gives 0.773; and LoRA adaptation of the pretrained model gives 0.650. Both the ordering LoRA $<$ scratch (16\% lower loss, versus 21\% for J1 with 10 matches) and the zero-shot gap are thus also reproduced with public data alone.  The experiment confirms, with a different simulator and league, the direction of the main result: synthetic pretraining followed by adaptation beats training on the real data alone.

\subsection{Plausibility of generated soccer trajectories}\label{sec:res-plaus}
We now turn to RQ2 and compare real with generated first halves (Section~\ref{sec:method-gen}): \emph{eSoccer real} (the 500 validation matches) versus \emph{eSoccer generated} (500 sequences generated by the pretrained model from the same matches), and \emph{J1 real} (all 306 matches) versus \emph{J1 generated} (306 sequences generated by LoRA-245 likewise). The J1 reference distribution comprises all 306 matches of the 2023 season, including the 245 adaptation matches. Each generated sequence has the same number of in-play frames as its source; play boundaries are the \eop\ tokens in generated data and the delimiters of Section~\ref{sec:data} in real data. Unless stated otherwise, a difference in means (generated minus real) is tested with Welch's $t$-test on per-match values, each match contributing one sample ($n=500$ and 306), and its size is judged against the between-match SD of the real per-match values. Two rates in Table~\ref{tab:plaus} are treated differently: restart-position consistency is a pooled proportion and receives a two-proportion Wald interval, whereas the offside-candidate rate is strongly skewed across matches, so its CI comes from a paired match-level bootstrap (5000 resamples of the match pairs).

\subsubsection{Physical plausibility}\label{sec:res-phys}
The three prompt frames are excluded from these checks. A valid transition connects two adjacent observations within the same play with finite coordinates for the entity being evaluated. A sequence is counted as a \emph{severe breakdown} if (i) some frame $S_t$ is malformed; (ii) in a sequence observed for at least 10 s, all 22 players remain simultaneously stationary in at least 95\% of valid frame-to-frame transitions or continuously for at least 10 s; or (iii) speeds exceed 12 m/s in at least 1\% of valid player transitions pooled across all 22 players, or 40 m/s in at least 1\% of valid ball transitions. No severe breakdown was found in any of the 500 eSoccer or 306 J1 sequences, real or generated, so the generated coordinates can be analyzed with the same tools as real data.

\begin{table}[htbp]
\caption{Restart-position consistency and offside candidates in real and generated first halves}\label{tab:plaus}
\renewcommand{\arraystretch}{1.17}
\begin{tabular*}{\textwidth}{@{\extracolsep{\fill}}lccc@{}}
\toprule
Dataset (matches) & Real & Generated & $\Delta$ [95\% CI] (percentage points) \\
\midrule
\multicolumn{4}{@{}l}{\emph{Restart-position consistency}} \\
eSoccer (500) & 88.0\% (1120/1273) & 87.7\% (1027/1171) & $-0.3$ [$-2.9$, $+2.3$] \\
J1 (306) & 96.8\% (6471/6686) & 97.9\% (7744/7907) & $+1.2$ [$+0.6$, $+1.7$] \\
\midrule
\multicolumn{4}{@{}l}{\emph{Offside-candidate rate per \eop}} \\
eSoccer (500) & 2.18\% & 1.65\% & $-0.53$ [$-1.20$, $+0.11$] \\
J1 (306) & 2.54\% & 1.52\% & $-0.99$ [$-1.31$, $-0.67$] \\
\bottomrule
\end{tabular*}
\tabnote{The difference $\Delta$ is generated minus real. Restart-position consistency is the pooled proportion of line-exit candidates followed by a ball position in the appropriate restart region (throw-in for a touch-line exit, goal kick or corner kick for a goal-line exit). Its 95\% confidence interval (CI) is a two-proportion Wald interval. Offside-candidate rates are pooled over play boundaries detected as described in Section~\ref{sec:res-rule}. For these rates, $\Delta$ is the mean of paired match-level differences, with a paired bootstrap CI from 5000 resamples. The J1 estimate therefore differs from the difference of the pooled rates ($-1.02$ percentage points).}
\end{table}

\subsubsection{Rule consistency}\label{sec:res-rule}
\begin{figure}[htbp]
\centering
\includegraphics[width=\linewidth]{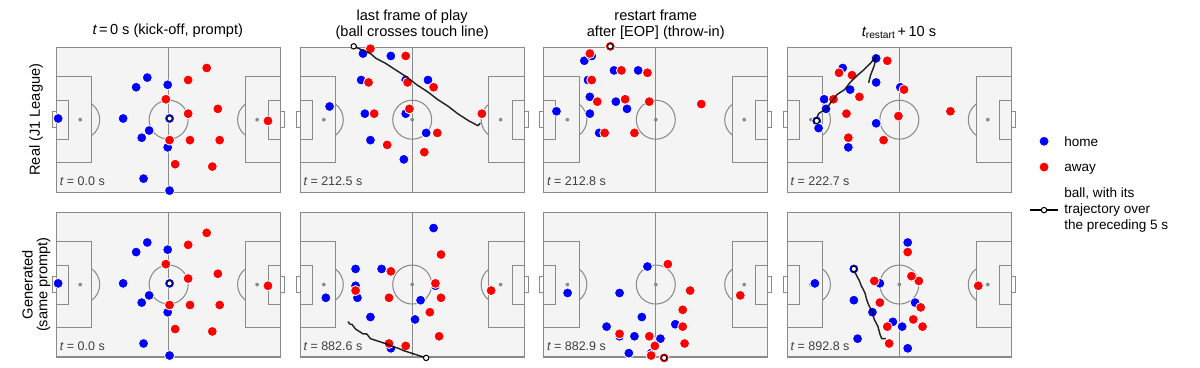}
\caption{\textbf{A real and a generated throw-in in the J1 League.} The real first half (top) and generated first half (bottom) begin with the same three prompt frames (left). The middle columns show the last frame of a play in which the ball crosses the touch line and the first frame after \eop. The model generates a throw-in configuration without a restart-type label. The rightmost column shows play 10 s after each restart. The ball trajectory covers the preceding 5 s.}\label{fig:snap}
\end{figure}

Rule consistency asks whether the play boundaries produced by the model connect to restarts as the laws of the game prescribe, although no restart-type label was ever given (the model sees only \eop); we examine the ball position immediately before and after each boundary. This check is limited to restart positions. The restarting team, last-touch team, and required choice between a goal kick and a corner kick are not evaluated. A play is a \emph{line-exit candidate} if it ends with the ball near a touch line ($|z|\geq33$ m, $|x|\leq52$ m on a 105 m $\times$ 68 m pitch) or near a goal line outside the goal mouth ($|x|\geq52$ m, $|z|>4$ m), and the restart is \emph{position-consistent} if the first ball position of the next play lies in the throw-in region ($|z|\geq33$ m, $|x|\leq52$ m) after a touch-line exit, or in the goal-kick ($|x|\geq44.5$ m, $|z|\leq10$ m) or corner-kick ($|x|\geq52$ m, $|z|\geq33$ m) region after a goal-line exit, with the same conditions for all groups. In eSoccer, 88.0\% (1120/1273) of the line-exit candidates in real data and 87.7\% (1027/1171) in generated data are position-consistent (difference $-0.3$ points, 95\% CI $[-2.9,\,+2.3]$); in J1, the rates are 96.8\% (6471/6686) for real and 97.9\% (7744/7907) for generated data ($+1.2$ points, $[+0.6,\,+1.7]$; Table~\ref{tab:plaus}). Generated trajectories thus attain restart-position consistency comparable to that of real data under our coordinate-based criterion, in both domains; Fig.~\ref{fig:snap} illustrates this on one J1 match, where the frame after a generated \eop\ following a touch-line exit shows a throw-in configuration. (The lower eSoccer rates stem from the strict corner condition on the grid; relaxing it by 1 m gives about 99\%.) The line-exit candidates themselves are more numerous in generated J1 data (7907 versus 6686, $+18\%$) although the mean play duration differs by only $-4\%$ (Section~\ref{sec:res-dur}): a larger share of generated plays meets our line-exit-candidate criterion.

As an exploratory probe of a more demanding rule, we also detect offside-like sequences from the coordinates alone: within 5 s before each \eop\ we search for a pass (the ball leaving a player) whose receiver, at the pass and at the next observation, is in the opponent's half and more than 1 m beyond both the ball and the second-last defender. The candidate rate per play boundary is 2.18\% in real and 1.65\% in generated eSoccer data (difference $-0.53$ points, bootstrap 95\% CI $[-1.20,\,+0.11]$), and 2.54\% in real and 1.52\% in generated J1 data ($-0.99$ points as the mean per-match difference, $[-1.31,\,-0.67]$): generated J1 data produce offside-like situations less often than real matches. Since this position-based detector cannot observe the referee's decision and captures only a small fraction of the officially recorded J1 offsides, we read it as a lower frequency of a class of events rather than as an offside rate.

\subsection{Statistical properties of soccer dynamics}\label{sec:res-stat}
Finally, we compare standard match statistics between real and generated data in both domains (Table~\ref{tab:stats}; Figs.~\ref{fig:dist} and \ref{fig:speed}). Means and SDs are those of the per-match values across matches, the estimator to which the $t$-tests refer, whereas the histograms, percentiles, and distances pool all plays or frames. Distances between the pooled distributions are the Jensen--Shannon (JS) divergence in bits for goal counts and, for continuous statistics, the 1-Wasserstein distance (WD) after normalizing each distribution by its mean (dimensionless; raw values are given in the text).

\begin{table}[htbp]
\caption{Match-level statistics of real and generated first halves}\label{tab:stats}
\renewcommand{\arraystretch}{1.18}
\setlength{\tabcolsep}{2.3pt}
\begin{tabular*}{\textwidth}{@{\extracolsep{\fill}}lcccrrcc@{}}
\toprule
Statistic & Real & Generated & $\Delta$ [95\% CI] & Rel. & $|\Delta|/\mathrm{SD}_{\mathrm{real}}$ & $p$ & Distance \\
 & Mean / SD & Mean / SD & & (\%) & & & \\
\midrule
\multicolumn{8}{@{}l}{\emph{eSoccer (500 validation matches)}} \\
Goals per half & 2.10 / 1.30 & 1.76 / 1.33 & $-$0.33 [$-$0.50, $-$0.17] & $-$16 & 0.25 & $<$0.001 & JS 0.0183 \\
Play duration (s) & 113.4 / 41.3 & 120.1 / 40.8 & $+$6.6 [$+$1.5, $+$11.7] & $+$5.9 & 0.16 & 0.011 & WD 0.0333 \\
Player speed (m/s) & 1.253 / 0.042 & 1.228 / 0.043 & $-$0.025 [$-$0.030, $-$0.020] & $-$2.0 & 0.6 & $<$0.001 & WD 0.0422 \\
Ball speed (m/s) & 3.16 / 0.11 & 3.05 / 0.10 & $-$0.11 [$-$0.12, $-$0.10] & $-$3.5 & 1.0 & $<$0.001 & WD 0.0354 \\
Nearest distance (m) & 2.26 / 0.12 & 2.19 / 0.12 & $-$0.072 [$-$0.087, $-$0.057] & $-$3.2 & 0.6 & $<$0.001 & WD 0.0386 \\
\midrule
\multicolumn{8}{@{}l}{\emph{J1 League (306 matches)}} \\
Goals per half & 1.14 / 1.11 & 0.90 / 0.99 & $-$0.24 [$-$0.41, $-$0.07] & $-$21 & 0.22 & 0.005 & JS 0.0145 \\
Play duration (s) & 33.3 / 8.4 & 32.0 / 4.8 & $-$1.3 [$-$2.4, $-$0.2] & $-$3.9 & 0.15 & 0.019 & WD 0.0232 \\
Player speed (m/s) & 2.376 / 0.112 & 1.978 / 0.056 & $-$0.398 [$-$0.412, $-$0.384] & $-$16.8 & 3.6 & $<$0.001 & WD 0.0751 \\
Ball speed (m/s) & 7.01 / 0.30 & 6.09 / 0.22 & $-$0.92 [$-$0.96, $-$0.88] & $-$13.1 & 3.1 & $<$0.001 & WD 0.0402 \\
Nearest distance (m) & 1.86 / 0.13 & 1.94 / 0.19 & $+$0.083 [$+$0.057, $+$0.110] & $+$4.5 & 0.6 & $<$0.001 & WD 0.0667 \\
\bottomrule
\end{tabular*}
\tabnote{Means and standard deviations (SDs) are calculated across matches, with one observation per match. $\Delta$ is the generated mean minus the real mean. The 95\% confidence intervals and $p$ values are based on Welch's $t$-test. Rel.\ expresses $\Delta$ as a percentage of the real mean. $|\Delta|/\mathrm{SD}_{\mathrm{real}}$ expresses the absolute difference in units of the between-match SD of the real data. JS is the Jensen--Shannon divergence in bits. WD is the dimensionless 1-Wasserstein distance between the pooled distributions after each is normalized by its mean. Goals are counted using the same position-based detector for both domains (Section~\ref{sec:res-goal}). Nearest distance is the distance from the ball to the nearest player.}
\end{table}

\subsubsection{Goal-count distribution}\label{sec:res-goal}
We count the goals per first half (both teams) with the same position-based detector in all groups: a goal is a play after the first that starts from a kick-off configuration (ball at the center spot). On J1 real data the detector gives 1.14 goals per half against 1.15 in the official record. The mean count is 2.10 for real and 1.76 for generated eSoccer halves (difference $-0.33$, 95\% CI $[-0.50,\,-0.17]$) and 1.14 for real and 0.90 for generated J1 halves ($-0.24$, $[-0.41,\,-0.07]$, $p=0.005$): generated halves contain fewer goals in both domains, by about a quarter of the between-match SD. A Poisson fit with the sample mean as rate (dashed lines in Fig.~\ref{fig:dist}(a) and (b)), tested with Pearson's $\chi^2$ statistic and a 5000-replicate parametric bootstrap, is rejected at the 5\% level only for real eSoccer ($p=0.019$; variance-to-mean ratio 0.80). The JS divergence between the real and generated distributions is 0.0183 bits for eSoccer and 0.0145 bits for J1: the shapes are very similar, shifted toward fewer goals.

\subsubsection{Play-duration distribution}\label{sec:res-dur}
Play duration is the interval between consecutive play boundaries (\eop\ in generated data). Averaged per match and then across matches, it is 113.4 s in real and 120.1 s in generated eSoccer data (difference $+6.6$ s, 95\% CI $[+1.5,\,+11.7]$, $p=0.011$) and 33.3 s in real and 32.0 s in generated J1 data ($-1.3$ s, $[-2.4,\,-0.2]$, $p=0.019$); both differences are below 0.2 between-match SDs. Pooling all plays instead gives 103.2 versus 109.9 s and 32.2 versus 31.3 s; the mean-normalized WD is 0.0333 for eSoccer (8.07 s in raw units) and 0.0232 for J1 (0.945 s). The threefold difference in play duration between eSoccer and J1 is one of the largest domain gaps, and the LoRA-adapted model reproduces the J1 value to within 4\% with a distribution of the same shape (Fig.~\ref{fig:dist}(c) and (d)); in eSoccer the generated plays are 6\% longer, that is, the model emits \eop\ somewhat less often than the engine.

\subsubsection{Distribution of the distance from the ball to the nearest player}\label{sec:res-dmin}
\begin{figure}[htbp]
\centering
\includegraphics[width=132mm]{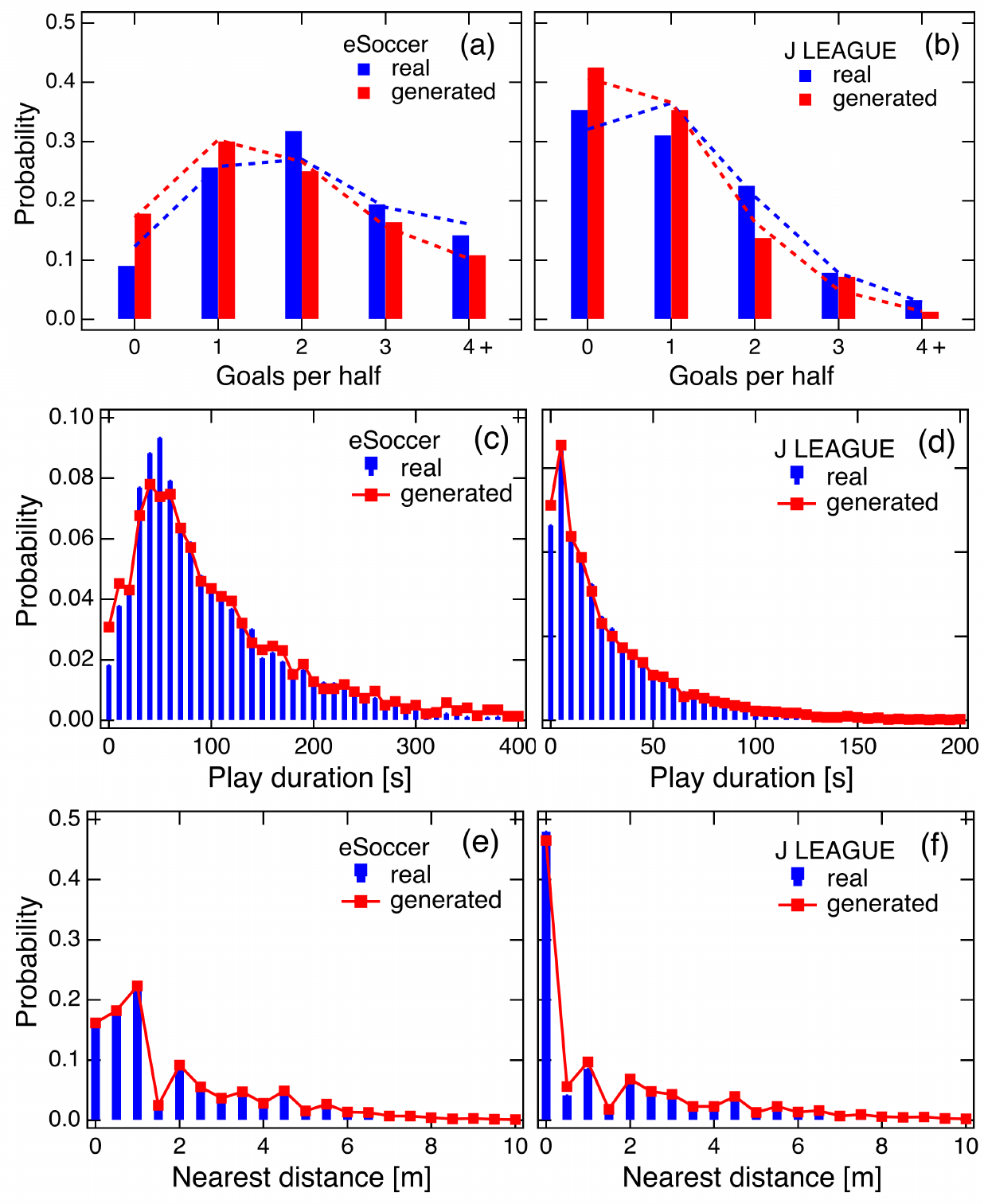}
\caption{\textbf{Goals, play duration and distance from the ball to the nearest player.} The left column shows 500 eSoccer validation matches and the right column shows 306 J1 matches. \textbf{a, b} Goals per first half for both teams combined, counted with the position-based detector of Section~\ref{sec:res-goal} rather than taken from the official record. Dashed lines show Poisson fits with the sample mean. The fit is rejected only for real eSoccer at the 5\% level ($p=0.019$). \textbf{c, d} Play duration between consecutive \eop\ tokens in 10-s bins for eSoccer and 5-s bins for J1. \textbf{e, f} Distance per frame in 0.5-m bins. The comb-like pattern reflects grid quantization. Distributions pool observations across matches. Table~\ref{tab:stats} reports match-level means and 95\% CIs.}\label{fig:dist}
\end{figure}

The per-frame distance from the ball to the nearest of the 22 players, averaged per match, is 2.26 m in real and 2.19 m in generated eSoccer data (difference $-0.072$ m, 95\% CI $[-0.087,\,-0.057]$) and 1.86 m in real and 1.94 m in generated J1 data ($+0.083$ m, $[+0.057,\,+0.110]$); both differences are significant ($p<0.001$) but amount to 0.6 between-match SDs, and the mean-normalized WD is 0.0386 for eSoccer and 0.0667 for J1 (0.075 and 0.125 m in raw units). The domain gap is again large (Fig.~\ref{fig:dist}(e) and (f); Section~\ref{sec:intro}), and the adapted model reproduces the body of the J1 distribution with a heavier tail: the 95th and 99th percentiles of the pooled distributions are 6.83 and 9.98 m (real) versus 7.13 and 11.83 m (generated) in J1, against 6.28 and 9.09 m versus 6.24 and 9.06 m in eSoccer, that is, the generated ball is occasionally farther from every player than in real play.

\subsubsection{Player and ball speed distributions}\label{sec:res-speed}
\begin{figure}[htbp]
\centering
\includegraphics[width=130mm]{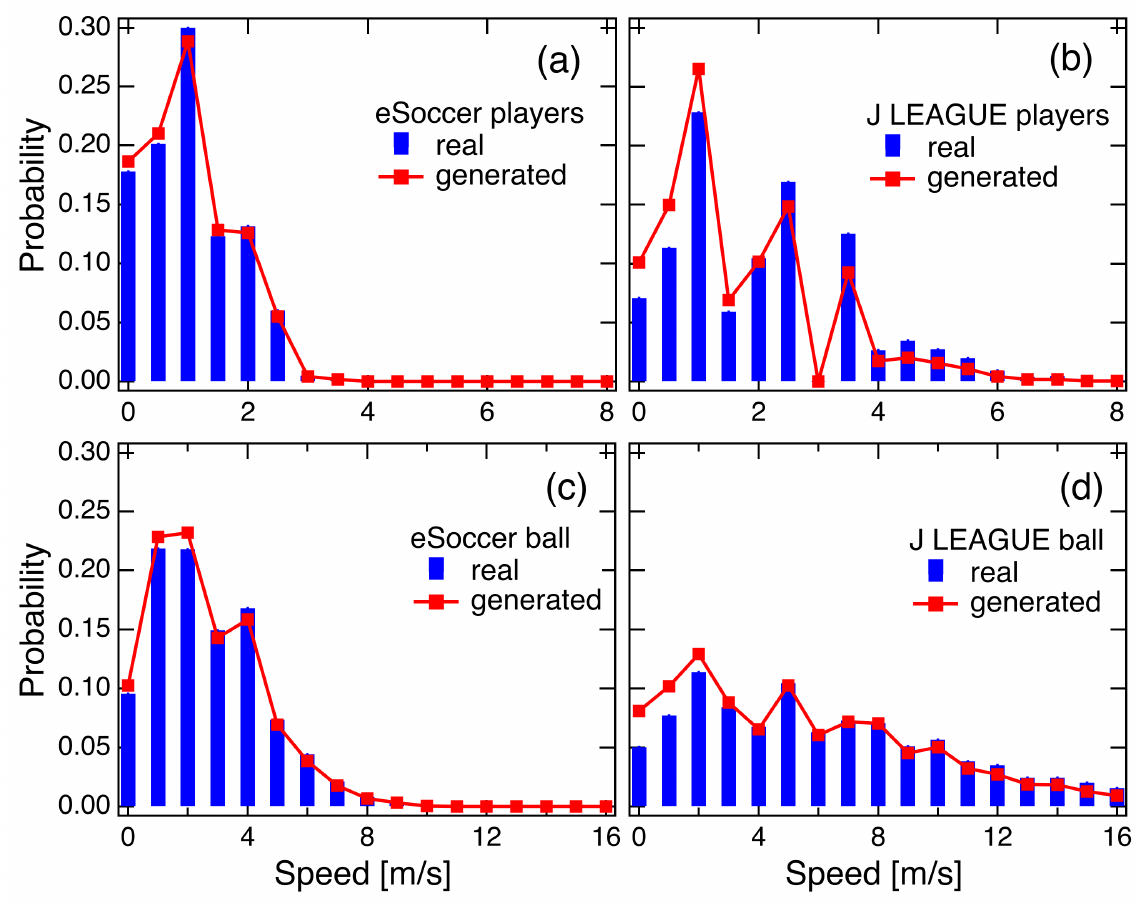}
\caption{\textbf{Player and ball speed distributions in real and generated first halves.} Panels \textbf{a, b} show player speeds in bins of 0.5 m/s and \textbf{c, d} show ball speeds in bins of 1 m/s. The left column shows 500 eSoccer validation matches and the right column shows 306 J1 matches. Speeds are based on within-play displacements over approximately 1 s, pooling all 22 players for player speeds (Section~\ref{sec:res-speed}). In both domains the generated distribution follows the real one, although the domains differ about twofold in speed. The comb-like pattern in J1 reflects grid quantization. Distributions pool observations across matches. Table~\ref{tab:stats} reports match-level means and 95\% CIs.}\label{fig:speed}
\end{figure}

Speeds are computed on the quantized grid from displacements over about 1 s within a play (two frame intervals, 1.0 s, in eSoccer and three, 0.96 s, in J1), taken without overlap from the start of each play, with the 22 players pooled. Fig.~\ref{fig:speed} compares the resulting distributions. The two domains differ about twofold in speed (per-match means of real data: 1.253 m/s in eSoccer versus 2.376 m/s in J1 for players, and 3.16 versus 7.01 m/s for the ball): eSoccer players seldom exceed 3 m/s and the eSoccer ball 8 m/s, speeds that are common in J1. In each domain the generated distribution follows the real one over the whole range, with peaks at the same speeds (including the comb-like pattern imposed by the grid) and a tail over the same range of speeds: after adaptation, the generator produces speeds distributed as in professional matches, not as in the game engine on which it was pretrained. The overlap of the generated and real histograms binned as in Fig.~\ref{fig:speed}, $\sum_b\min(p_b,q_b)$ with $p_b$ and $q_b$ the real and generated probabilities of bin $b$, is 97.7\% (players) and 96.8\% (ball) in eSoccer and 88.7\% and 92.6\% in J1, and the mean-normalized WD, which compares the shapes of the distributions after each is scaled by its mean, is 0.0422 and 0.0354 in eSoccer and 0.0751 and 0.0402 in J1 (Table~\ref{tab:stats}).

The part of the J1 distributions that does not overlap is a displacement of probability from high to low speeds: the share of player observations below 0.5 m/s, that is, without displacement on the grid over about 1 s, is 10.1\% in generated against 7.1\% in real data and that above 4 m/s 7.2\% against 12.9\%; the share of ball observations below 2 m/s is 18.3\% against 12.7\% and that above 9 m/s 23.0\% against 29.6\%, whereas the intermediate range of the ball distribution (3.5--8 m/s) is reproduced. The mean speed of the player observations above 4 m/s is almost the same (5.15 versus 5.24 m/s): generated players run about as fast as real ones, but less often. The per-match mean speeds of generated J1 halves are accordingly lower than those of real ones: 1.978 versus 2.376 m/s for players ($-0.398$ m/s, 95\% CI $[-0.412,\,-0.384]$, $-16.8\%$) and 6.09 versus 7.01 m/s for the ball ($-0.92$ m/s, $[-0.96,\,-0.88]$, $-13.1\%$), that is, 3.6 and 3.1 between-match SDs; the 95th percentiles are 4.54 versus 5.11 m/s for players and 14.37 versus 15.83 m/s for the ball. In eSoccer the means agree to within 4\%: 1.228 versus 1.253 m/s for players ($-0.025$ m/s, $[-0.030,\,-0.020]$) and 3.05 versus 3.16 m/s for the ball ($-0.11$ m/s, $[-0.12,\,-0.10]$), significant ($p<0.001$, as in J1) but small differences of 0.6 and 1.0 between-match SDs. Reducing the shift toward low speeds in J1 is the concrete target for improvement.

\FloatBarrier
\section{Discussion}\label{sec:discussion}

\subsection*{Sim-to-real pretraining is data-efficient}
eSoccer pretraining beat scratch training at every data size, with the gain largest where data are scarcest (Section~\ref{sec:res-eff}). At the same time, the zero-shot loss of 1.196 versus 0.646 after adaptation shows that eSoccer alone cannot reproduce the J1 League: the domain gap is quantified in the loss, and correction by real data is indispensable. eSoccer nevertheless works as a pretraining source because it supplies, at scale, the transferable structure common to the two domains (the reality-gap situation of sim-to-real transfer \cite{b14,b15}).

\subsection*{LoRA versus full fine-tuning in the data-limited regime}
The two pretrained strategies reach similar best losses (a difference of 0.006--0.008), so we do not claim that LoRA is more accurate; what differs is robustness and cost. Biderman \emph{et al.} \cite{b26} found that LoRA learns less and forgets less than full fine-tuning, its low-rank constraint acting as a regularizer that preserves the pretrained representation; with at most 245 target matches this shows up not as a lower loss but in the training dynamics: LoRA showed less post-optimum degradation than full fine-tuning in the evaluated settings, which makes it the safer choice when checkpoint selection is noisy, at one tenth of the trainable parameters. Since \cite{b26} reports that full fine-tuning prevails with sufficiently large target data, we restrict the claim to the data-scarce sim-to-real regime. In both strategies the weight changes concentrate in layers 3--6; in full fine-tuning the embeddings and output layer stay near their pretrained values, which is compatible with a position vocabulary and output format shared by the two domains, but we state this as a hypothesis drawn from full fine-tuning alone, since under LoRA these layers are frozen by construction.

\subsection*{Generated halves follow the distributions of real matches}
Beyond cross-entropy, we evaluated, in halves generated freely from a three-frame prompt, physical plausibility, restart-position consistency, and the distributions of goals, play duration, speed, and ball-to-player distance. The generated sequences showed no severe breakdowns under our predefined criteria, and their restart-position consistency was comparable to that of real data under our coordinate-based criterion, in both domains and without explicit restart-type labels. The distributions of play duration, ball-to-nearest-player distance, and player and ball speeds followed the real ones in both domains (Figs.~\ref{fig:dist} and \ref{fig:speed}), although eSoccer and J1 differ threefold in play duration and about twofold in speed: adaptation to real data moved the generator from the statistics of the game engine to those of professional matches. The agreement was closest for play duration and ball-to-nearest-player distance, reproduced to within $\pm5\%$ in the J1 League; the J1 speed distributions were shifted toward low speeds (mean player and ball speeds 17\% and 13\% lower), and goals and offside-like candidates were somewhat fewer; in eSoccer the four non-goal statistics stayed within $-4$ to $+6\%$. The lower mean player speed arises because generated players run less often and stand still more often, not because they run more slowly, and fast balls are likewise less frequent (Section~\ref{sec:res-speed}). The origin of this shift remains to be identified. The token representation alone does not account for it, since the same model reproduces the eSoccer speeds to within 4\%; the shift has the direction of the source domain, in which players and the ball move about half as fast, and only 245 real matches were available for adaptation. Fine-scale motion, which the $0.87\;\mathrm{m}\times1.13\;\mathrm{m}$ grid resolves only as occasional changes of cell, and the model size, which we did not vary, are further candidates. The basic temporal and rule structure of the game and the form of its kinematic distributions thus transfer, and the shift toward low speeds and the lower event frequencies in the J1 League are where improvement should be sought. Moreover, the between-match variability of the generated J1 halves (SD of the per-match means) is about half that of the real ones (play duration 4.8 versus 8.4 s, player speed 0.056 versus 0.112 m/s): single samples at $T=1.0$ are less diverse across matches than reality and tend toward the average.

\subsection*{Limitations}
The main experiment uses professional-soccer data from a single league and season. The J1 generation analysis uses the full 2023 season, including the adaptation matches, as its reference: with a near-identical kick-off prompt, a 4089-token window, and $T=1.0$, each generated half is a sample from the learned distribution rather than a recollection of its source, so the evaluation measures within-season distributional fidelity; generalization to other seasons and leagues is untested. Goals and offsides are inferred from position sequences rather than from event records, so they are candidates rather than officiated events (the goal detector reproduces the official J1 count to within 1.15\%). The evaluation covers physics, rules, and univariate statistics, not tactical collective dynamics such as formations, pressing, and team compactness \cite{b2}; each real match has a single generated counterpart, and the within-frame serialization order is fixed. Future work should verify the approach on multiple leagues, with multiple generated samples per match, tactical indicators, and alternative orderings.

\section{Conclusions}\label{sec:conclusion}
We proposed a data-efficient sim-to-real framework for multi-agent trajectory generation in professional soccer, in which a LLaMA-style autoregressive model is pretrained on large-scale eSoccer trajectories and adapted to real professional-soccer tracking data using LoRA. Its target is not the short-horizon prediction or imputation of a local play but the generation of a whole half: starting from three frames and receiving no further real input, the model generates the in-play trajectories of all 22 players and the ball to the end of the half, and because play endings and restarts are handled within the same sequence model, generation continues across play boundaries without explicit restart-type labels. The results show that simulation-based pretraining substantially reduces the amount of real tracking data required for adaptation: LoRA using approximately 50 J1 League matches achieved a test loss comparable to scratch training using 245 matches, and, at the 10-match scale of open datasets, the level of about 130 scratch matches; full fine-tuning and LoRA reached similar best losses. Over this horizon, none of the 500 eSoccer and 306 J1 first halves generated met our predefined severe-breakdown criteria, restart-position consistency under our coordinate-based criterion was comparable to real data, and the distributions of play duration, ball-to-nearest-player distance, and speed followed those of real matches in both domains; in the J1 League the speed distributions were shifted toward lower speeds (mean player and ball speeds 13--17\% lower) and some event frequencies were lower. An open-data experiment with FootySim and SkillCorner reproduced the transfer benefit (cross-entropy 0.773 to 0.650). These findings suggest that large-scale simulated soccer trajectories can provide transferable spatiotemporal structure for generating professional soccer over whole halves, even when real tracking data are scarce.

\backmatter
\section*{List of abbreviations}
\noindent
\textbf{ADE} average displacement error,
\textbf{AI} artificial intelligence,
\textbf{CI} confidence interval,
\textbf{DF} defender,
\textbf{EOF} end of frame,
\textbf{EOP} end of play,
\textbf{eSoccer} soccer video games,
\textbf{FDE} final displacement error,
\textbf{fps} frames per second,
\textbf{FW} forward,
\textbf{GK} goalkeeper,
\textbf{GPU} graphics processing unit,
\textbf{J1} J1 League, the first division of Japan's professional soccer league,
\textbf{JS} Jensen--Shannon,
\textbf{LLaMA} Large Language Model Meta AI,
\textbf{LoRA} low-rank adaptation,
\textbf{MF} midfielder,
\textbf{NBA} National Basketball Association,
\textbf{RL} reinforcement learning,
\textbf{RoPE} rotary position embedding,
\textbf{RQ} research question,
\textbf{SD} standard deviation,
\textbf{WD} 1-Wasserstein distance.

\section*{Declarations}

\subsection*{Ethics approval and consent to participate}
Not applicable. The study used existing match data provided by DataStadium Inc.\ under an academic agreement with Rissho University and by SkillCorner through its open data program; it involved no experiments on human participants or animals.

\subsection*{Consent for publication}
Not applicable. The results are presented as aggregate statistics and pitch diagrams without player names or personal identifiers.

\subsection*{Availability of data and materials}
Konami Digital Entertainment Co., Ltd.\ supplied the \eFootball{} match logs for this study~\cite{b24}. The logs cannot be redistributed. The 2023 J1 League tracking data were obtained under a paid academic agreement between Rissho University and DataStadium Inc. Enquiries about access should be directed to DataStadium Inc.~\cite{b18}. So that the transfer experiment can be reproduced without these data, we replicated it with openly available data, which are provided by the following sources. The simulator used to generate the 5000 simulated matches is available from the FootySim repository~\cite{b23}, and the Australian A-League tracking data and match list are available from the SkillCorner Open Data repository~\cite{b13}.

\subsection*{Competing interests}
The authors declare that they have no competing interests.

\subsection*{Funding}
This work was supported by the Japan Society for the Promotion of Science (JSPS) Grants-in-Aid for Scientific Research (KAKENHI), grants JP25K01453, JP25K08191 and JP26K01163, and by the Ministry of Education, Culture, Sports, Science and Technology (MEXT) program Supporting Pioneering Research through AI for 1,000 Discovery challenges (SPReAD), grant JPMXP1726298309.

\subsection*{Authors' contributions}
TM conceived the study, designed the research plan, developed the structure of the manuscript, wrote the manuscript and supervised the project. SF developed and trained the model. AI (Atushi Ishikawa) led the design of the analytical approach. TN conducted the match-level statistical analyses. HI conducted the statistical analyses of individual player and ball trajectories. All authors read and approved the final manuscript.

\subsection*{Acknowledgements}
The authors gratefully acknowledge Konami Digital Entertainment Co., Ltd.\ for providing the \eFootball{} match logs used as the eSoccer pretraining data in this study free of charge. The authors also thank DataStadium Inc.\ for providing the tracking data for the 2023 J1 League season under a paid academic agreement with Rissho University.

\subsection*{Authors' information}
\noindent ORCID identifiers\par
\noindent
Takayuki Mizuno \href{https://orcid.org/0000-0003-1332-076X}{0000-0003-1332-076X}\\
Shouji Fujimoto \href{https://orcid.org/0000-0001-7195-634X}{0000-0001-7195-634X}\\
Atushi Ishikawa \href{https://orcid.org/0000-0003-2148-2910}{0000-0003-2148-2910}\\
Takuma Narizuka \href{https://orcid.org/0000-0001-6721-4431}{0000-0001-6721-4431}\\
Hiroshi Iyetomi \href{https://orcid.org/0000-0001-8867-5261}{0000-0001-8867-5261}

\end{document}